\documentclass[10pt,twocolumn,letterpaper]{article}
\usepackage[OT1]{fontenc}
\PassOptionsToPackage{table}{xcolor}
\usepackage[pagenumbers]{cvpr}
\usepackage{arxivtitle}
\usepackage{times}
\usepackage{epsfig,graphicx}
\usepackage{amsmath,amssymb,booktabs,array,multirow}
\usepackage[table]{xcolor}
\usepackage{microtype}
\usepackage{tikz,pgfplots}
\usetikzlibrary{arrows.meta,positioning,calc}
\pgfplotsset{compat=1.18}
\definecolor{cvprblue}{rgb}{0.21,0.49,0.74}
\usepackage[pagebackref,breaklinks,colorlinks,allcolors=cvprblue]{hyperref}
\hypersetup{pdftitle={PreFeR: Preservation-aware Feature Refinement for Partially Relevant Video Retrieval},pdfauthor={Qihao Lv, Mingyang Gao, Zhi Gao, Wei Wu, Xiaomeng Fan, Yuwei Wu, Yunde Jia}}
\def\confName{CVPR}
\def\confYear{2027}

\definecolor{preferPreserve}{HTML}{B65C1E}
\definecolor{preferFeature}{HTML}{168270}
\definecolor{preferRefine}{HTML}{3266A4}
\DeclareRobustCommand{\prefername}{\textbf{\textcolor{preferPreserve}{Pre}\textcolor{preferFeature}{Fe}\textcolor{preferRefine}{R}}}
\DeclareRobustCommand{\preferfullname}{\textbf{\textcolor{preferPreserve}{Pre}}servation-aware \textbf{\textcolor{preferFeature}{Fe}}ature \textbf{\textcolor{preferRefine}{R}}efinement}
\newcounter{algorithm}
\definecolor{FullGreen}{HTML}{E2EFD9}
\definecolor{GroupGray}{HTML}{F2F2F2}
\newcommand{\meanSD}[2]{\ensuremath{#1\,{\scriptstyle\pm\,#2}}}
\begin{document}
\title{\prefername: Preservation-aware Feature Refinement\\for Partially Relevant Video Retrieval}
\author{Qihao Lv$^{1,*}$,\quad Mingyang Gao$^{1,*}$,\quad Zhi Gao$^{1}$,\quad Wei Wu$^{1}$,\\[1pt]
Xiaomeng Fan$^{1}$,\quad Yuwei Wu$^{1}$,\quad Yunde Jia$^{2}$\\[4pt]
{\normalsize $^{1}$Beijing Key Laboratory of Intelligent Information Technology,}\\
{\normalsize School of Computer Science \& Technology, Beijing Institute of Technology}\\[1pt]
{\normalsize $^{2}$Guangdong Laboratory of Machine Perception and Intelligent Computing, Shenzhen MSU-BIT University}}
\maketitle
\begingroup
\renewcommand{\thefootnote}{\fnsymbol{footnote}}
\footnotetext[1]{These authors contributed equally.}
\endgroup
\begin{abstract}
Partially relevant video retrieval (PRVR) aims to retrieve untrimmed videos that contain a moment matching a text query. Existing methods built on CLIP frame features face a granularity mismatch: CLIP aligns one image with one caption, whereas a PRVR query describes a moment that unfolds across frames. However, conventional temporal modeling matches queries solely against adapted features, causing video-level supervision to distort original frame-level semantics and weaken cross-domain generalization versus frozen CLIP. To bridge this mismatch, we propose \prefername{}, which injects temporal context into pretrained frame features while retaining them for final similarity scoring. Specifically, a detail-preserving branch refines frame features with local temporal context via a bounded residual update to align with token-pooled content queries. Meanwhile, complementary temporal branches capture context at frame and clip scales for sentence-level query matching. We further introduce a balanced contrastive objective to decouple multiple positive queries and equalize negative video weights. Experiments on four benchmarks demonstrate competitive in-domain retrieval performance and strong cross-domain transfer, with substantial gains over baseline methods in limited-data settings.
\end{abstract}

\par\smallskip\noindent\textbf{Code:} \url{https://github.com/nian2877/PreFeR}\par

\setlength{\abovedisplayskip}{7pt plus 2pt minus 2pt}
\setlength{\belowdisplayskip}{7pt plus 2pt minus 2pt}
\setlength{\abovedisplayshortskip}{0pt plus 2pt}
\setlength{\belowdisplayshortskip}{4pt plus 2pt minus 2pt}

\begin{figure*}[!t]
\centering
\includegraphics[width=\textwidth]{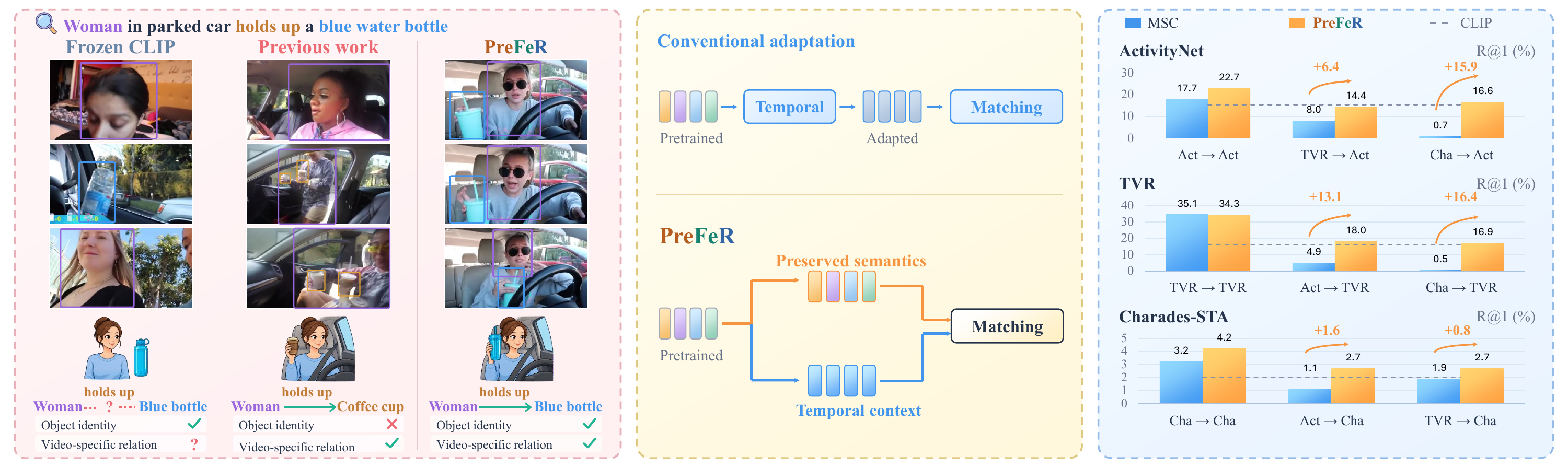}
\par\vspace{2pt}
\noindent\makebox[\textwidth][l]{%
\begin{minipage}[t]{0.405\textwidth}\centering\footnotesize (a) Preserving Semantics, Capturing Relations\end{minipage}%
\hspace{0.002\textwidth}%
\begin{minipage}[t]{0.295\textwidth}\centering\footnotesize (b) Adaptation strategies\end{minipage}%
\hspace{0.002\textwidth}%
\begin{minipage}[t]{0.296\textwidth}\centering\footnotesize (c) In-domain \& cross-domain\end{minipage}%
}
\caption{Illustration of preserving pretrained semantics while capturing video-specific relations for robust PRVR. (a) Top-ranked videos for the query ``Woman in parked car holds up a blue water bottle.'' Frozen CLIP matches a woman and a blue bottle shown in separate shots, previous work (MSC) retrieves a woman holding coffee cups, whereas \prefername{} retrieves the correct video. Boxes are illustrative object annotations. (b) \prefername{} combines preserved visual semantics with learned temporal context for matching. (c) In-domain and cross-domain R@1 on three datasets. Dashed lines denote frozen CLIP. $A\rightarrow B$ denotes training on $A$ and evaluation on $B$. Annotated gains are percentage-point improvements over MSC in cross-domain retrieval.}
\label{fig:reuse_motivation}
\end{figure*}

\section{Introduction}
Text-to-video retrieval (T2VR) aims to retrieve videos relevant to a natural language query~\cite{bain2021frozen,luo2021clip4clip,ma2022xclip}. Conventional T2VR datasets, such as MSR-VTT~\cite{xu2016msrvtt} and VATEX~\cite{wang2019vatex}, typically consist of short, trimmed videos paired with captions describing their overall content. Yet in real-world scenarios, untrimmed videos often contain multiple activities and scene transitions, while a query may refer to only a brief moment. Accordingly, Dong et al.~\cite{dong2022prvr} introduced partially relevant video retrieval (PRVR), where a video is considered relevant if it contains a moment matching the query. Unlike fully supervised moment retrieval, PRVR relies solely on video-level supervision without timestamp annotations~\cite{dong2022prvr}, forcing the model to implicitly localize query-relevant frames.

Pretrained vision--language models such as CLIP~\cite{radford2021learning} learn image--text alignment from large-scale paired data and are widely adopted in video retrieval~\cite{luo2021clip4clip,ma2022xclip}. Such pretraining aligns a single image with a caption, whereas a PRVR query describes a moment unfolding across multiple frames. This leads to a key design question: how can temporal adaptation bridge this granularity gap while preserving the fine-grained semantics of individual frames?

Existing PRVR methods typically build multiscale temporal representations atop pretrained features, enabling text queries to match video content at different temporal granularities~\cite{wang2024gmm,wang2024gmmv2,moon2025proto}. Yet when queries are matched solely against adapted features, video-level supervision drives the model to overfit domain-specific video patterns. Such adaptation erodes pretrained frame-level semantics, compromising the fine-grained alignment essential for cross-domain transfer. Figure~\ref{fig:reuse_motivation}(a) illustrates this challenge. Given the query ``Woman in parked car holds up a blue water bottle,'' frozen CLIP retrieves a video showing a woman and a blue bottle in separate shots. MSC~\cite{moon2025msc}, a state-of-the-art PRVR method, captures the holding-up action but confuses coffee cups with the queried blue bottle, overlooking a critical object-level distinction. This motivates temporal adaptation that preserves transferable visual semantics while capturing the temporal structure of the queried moment.

In this paper, we propose \prefername{} (\preferfullname), a framework that retains pretrained frame features for final similarity scoring during task-specific adaptation. To preserve fine-grained visual semantics, a detail-preserving branch refines pretrained frame features with windowed temporal context through a bounded residual update, keeping these details directly involved in retrieval. Complementary temporal branches learn residual updates at frame and clip scales, enriching the pretrained features with temporal context. For cross-modal matching, we derive a sentence query to assess contextual relevance and multiple content queries from token-level features to capture fine-grained semantic correspondences. By integrating their matching scores, our model uses both fine-grained visual details and temporal context to determine query--video relevance.

Our contributions are summarized as follows:
\begin{itemize}
\item We propose \prefername, a preservation-aware framework for PRVR that retains pretrained frame features in final similarity scoring while incorporating learned temporal context.
\item We develop a detail-preserving branch with bounded residual refinement and temporal branches at frame and clip scales. Matching these branches with content and sentence queries integrates fine-grained semantics and temporal context for video ranking.
\item We demonstrate that our model achieves state-of-the-art performance on multiple PRVR benchmarks. We further analyze its behavior under varying supervision and cross-dataset transfer.
\end{itemize}

\begin{figure*}[t]
\centering
\includegraphics[width=0.96\textwidth]{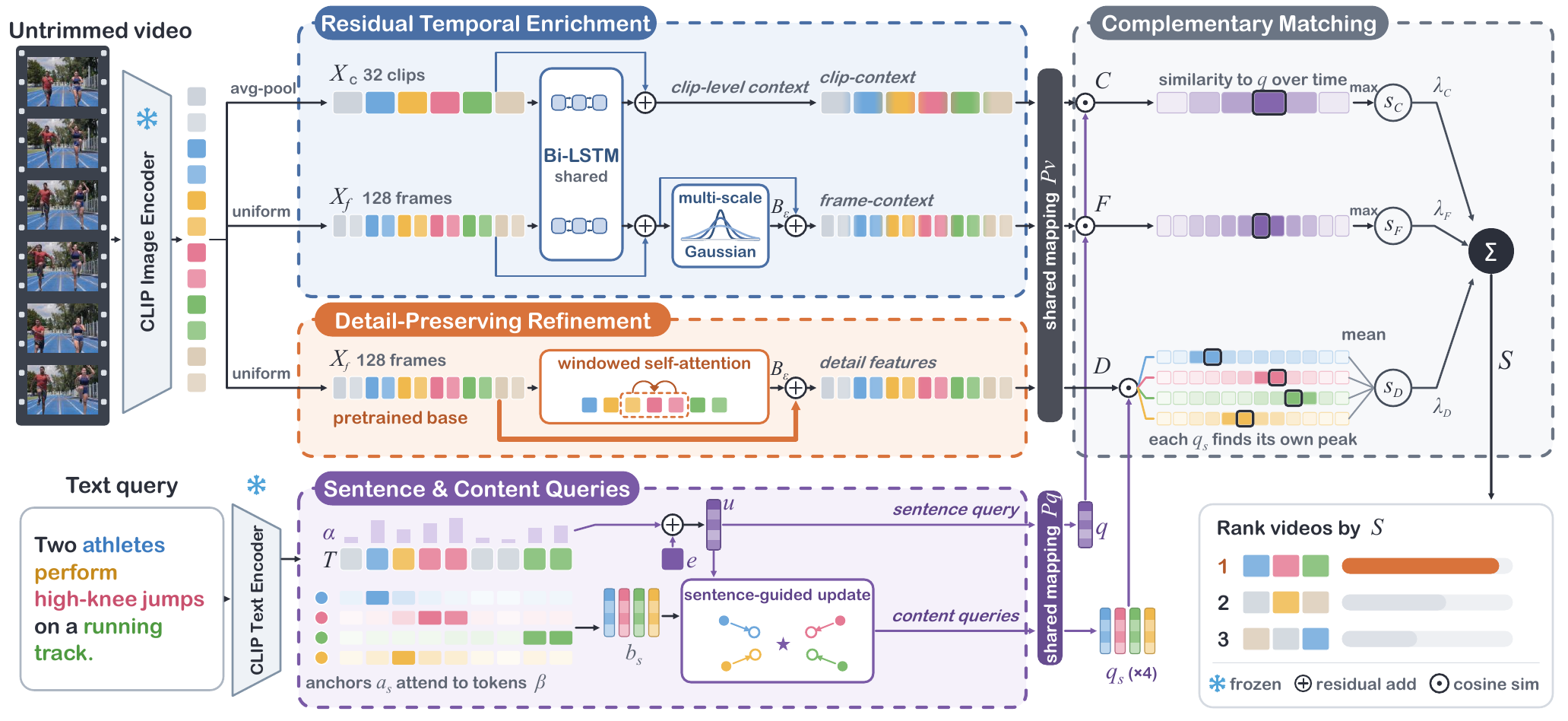}
\caption{Overview of \prefername{}. Given an untrimmed video and a text query, frozen CLIP encoders extract frame and text features. The detail-preserving branch refines frame features with windowed self-attention and a bounded residual update to preserve fine-grained semantics. Temporal branches enrich the pretrained features at frame and clip scales through a shared Bi-LSTM, with multiscale Gaussian refinement at the frame scale. Text features yield a sentence query and multiple sentence-guided content queries. Visual branches share $P_v$, and text queries share $P_q$. Content queries match detail features $D$, while the sentence query matches frame-context and clip-context representations $F$ and $C$. Their complementary scores are integrated into the final similarity $S$ for video ranking.}
\label{fig:method}
\end{figure*}

\section{Related Work}
\subsection{Partially Relevant Video Retrieval}
PRVR retrieves untrimmed videos containing query-relevant moments under video-level supervision. One line of work focuses on constructing temporal representations. MS-SL~\cite{dong2022prvr} combines frame- and clip-level representations, while GMMFormer variants~\cite{wang2024gmm,wang2024gmmv2} model temporal dependencies at multiple scales. Event-based methods~\cite{jiang2023pean,hou2024eventformer} and HLFormer~\cite{li2025hlformer} organize video content through events and semantic hierarchies, respectively. Other approaches represent videos using moment anchors~\cite{song2025amd} or learned prototypes~\cite{moon2025proto}. MamFusion~\cite{ying2025mamfusion} further combines Mamba-based sequence modeling with temporal fusion to capture long-range context.

Accurate retrieval also requires reliable cross-modal alignment. T-D3N~\cite{cheng2024td3n} models multi-granularity correspondences, while Jun et al.~\cite{jun2025granularity} decompose sentence semantics for frame-level matching. A$^3$PRVR~\cite{chen2026a3prvr} explicitly models action--object correspondences, and DreamPRVR~\cite{li2026dreamprvr} introduces diffusion-generated semantic registers for fine-grained matching. Beyond matching granularity, instance-level relationships~\cite{yin2024bgm} and ambiguity-aware learning~\cite{cho2025arl,zhang2025ral,li2026holmes} address uncertainty in query--video correspondence. CaptAin~\cite{chen2026captain} uses temporally aligned generated captions to strengthen cross-modal supervision and augment retrieval with caption--query matching.

\subsection{Pretrained Knowledge and Adaptation}
Vision--language pretraining provides a foundation for video retrieval. VideoCLIP~\cite{xu2021videoclip} learns joint video--text representations through contrastive pretraining, while CLIP-ViP~\cite{xue2023clipvip} adapts CLIP to video--language alignment. General adaptation strategies include learned prompts~\cite{zhou2022coop}, residual feature adapters~\cite{gao2024clipadapter}, and feature caches~\cite{zhang2022tipadapter}. For video retrieval, CLIP2Video~\cite{fang2021clip2video} and TS2-Net~\cite{liu2022ts2net} incorporate temporal structure, while X-Pool~\cite{gorti2022xpool} and DRL~\cite{wang2022drl} refine cross-modal matching through text-conditioned pooling and token-wise interactions, respectively. In PRVR, ProPy~\cite{pan2025propy} introduces interacting prompt pyramids, and ITA~\cite{seong2026ita} incorporates temporal interactions within CLIP.

Preserving pretrained knowledge is a complementary objective. In general vision--language adaptation, WiSE-FT~\cite{wortsman2022wiseft} interpolates zero-shot and fine-tuned model weights to improve robustness, while PromptSRC~\cite{khattak2023promptsrc} regularizes prompted representations toward those of frozen CLIP. For PRVR, QASIR~\cite{nishimura2024qasir} exploits pretrained models through super-image encoding, and TF-PRVR~\cite{kim2026tfprvr} organizes frozen features through adaptive temporal segmentation and graph-based relevance propagation. With task-specific training, DL-DKD~\cite{dong2023dldkd} balances teacher knowledge and task-specific learning through inheritance and exploration branches. MSC~\cite{moon2025msc} preserves pretrained text relations through relational supervision~\cite{park2019rkd} and aligns video representations across temporal scales. Our work retains pretrained frame features as the basis for bounded residual refinement, keeping frame-level semantics available for retrieval alongside learned temporal context.

\section{Method}
\label{sec:method}

\subsection{Overview}
\label{sec:method_inputs}

Given a text query $Q$ and an untrimmed video $V$, we learn their relevance from video-level text supervision. From the original pretrained video features, we independently construct a frame sequence $X^f$ by uniform sampling and a clip sequence $X^c$ by temporal-bin averaging. Text inputs comprise token features $T=\{t_\ell\}$ and an end-of-sequence (EOS) feature $e$. Following prior work~\cite{moon2025msc}, we use frozen pretrained video and text features. We use $\mathcal N$ to denote vector-wise $\ell_2$ normalization and $W_*$ to denote a learnable linear projection.

As shown in Fig.~\ref{fig:method}, the detail-preserving branch refines $X^f$ within short temporal windows, producing detail features $D$ for matching with $K_c$ sentence-guided content queries. Residual temporal enrichment processes $X^f$ and $X^c$, producing frame-context representations $F$ and clip-context representations $C$. Both temporal representations are matched with a sentence query $q$, and the resulting detail and temporal scores jointly determine video ranking.

\subsection{Detail-Preserving Refinement}
\label{sec:method_text}

\noindent\textbf{Bounded frame refinement.}
Fine-grained matching relies on frame-level semantic details. We retain these details through a dedicated branch that starts from $X^f$ before sequence-level temporal encoding, and use neighboring sampled frames to refine each frame representation. Neighborhood information is introduced through a bounded residual update, with the pretrained feature serving as its base.

Windowed self-attention aggregates neighboring sampled frames within $\mathcal W_i=\{j:|i-j|\leq r_w\}$. The projection $W_D$ maps the attention output to the input feature dimension. For a residual vector $r$, the smooth norm bound $B_\epsilon(r)=r/\sqrt{1+\|r\|_2^2/\epsilon^2}$ keeps the update norm below $\epsilon>0$:
\begin{equation}
 D=P_v\!\left(\mathcal N\!\left[X^f+
 B_\epsilon\!\left(W_D\operatorname{Attn}_{\mathrm{win}}(X^f)\right)\right]\right).
 \label{eq:local_reuse}
\end{equation}
The bound approximately preserves small residuals while limiting the update norm to $\epsilon$. The residual mapping $P_v$ is shared by the detail-preserving and temporal branches, applying the same visual transformation before matching.

\noindent\textbf{Sentence-guided content queries.}
To match the retained frame-level evidence, we construct content queries from pretrained token representations. Token pooling provides content representations, which are then refined using the complete sentence before matching with the detail features.

We introduce $K_c$ learnable anchors $\{a_s\}_{s=1}^{K_c}$, each producing a token-pooled content representation. Each anchor assigns attention weights over the valid token indices $\mathcal T$:
\begin{equation}
 \beta_{s\ell}=\frac{\exp(a_s^\top t_\ell/\tau_c)}
 {\sum_{k\in\mathcal T}\exp(a_s^\top t_k/\tau_c)}.
 \label{eq:content_assignment}
\end{equation}
We use $K_c=4$. The temperature $\tau_c$ controls the concentration of token weights, and the weighted token features form the normalized content representation $b_s=\mathcal N(\sum_{\ell\in\mathcal T}\beta_{s\ell}t_\ell)$.

Starting from the pretrained EOS feature $e$, we add a learned token summary to obtain the sentence representation $u$. A learned vector $w$ produces attention weights $\alpha_\ell=\operatorname{softmax}_\ell(w^\top t_\ell)$ over valid tokens:
\begin{equation}
 u=\mathcal N\!\left(e+W_T\sum_{\ell\in\mathcal T}\alpha_\ell t_\ell\right).
 \label{eq:sentence_query}
\end{equation}
We refine each content representation $b_s$ using the sentence-to-content difference $u-b_s$, enriching details such as entities and actions with the context of the complete description:
\begin{equation}
 q_s=P_q\!\left(\mathcal N\!\left[b_s+W_S(u-b_s)\right]\right).
 \label{eq:content_queries}
\end{equation}
The residual mapping $P_q$ applies the same text transformation to all refined content representations and the sentence representation $u$, yielding the content queries $q_s$ and sentence query $q=P_q(u)$. Content queries expose token-level information for matching with the detail features, while the sentence query evaluates frame and clip context. Definitions, dimensions, and initialization details of $P_v$ and $P_q$ are provided in the supplementary material.

\subsection{Residual Temporal Enrichment}
\label{sec:method_visual}

\noindent\textbf{Residual temporal adaptation.}
We use a bidirectional LSTM shared across frame and clip sequences to aggregate preceding and subsequent context. Its outputs provide residual updates to the pretrained features. For each granularity $g\in\{f,c\}$, we compute
\begin{equation}
 H^g=\mathcal N\!\left(X^g+W_H\operatorname{BiLSTM}(X^g)\right).
 \label{eq:context_encoder}
\end{equation}
This design complements pretrained visual semantics with order-sensitive temporal context at both resolutions. Section~\ref{sec:encoder-controls} examines the encoder choice.

\noindent\textbf{Multiscale residual enrichment.}
For neighborhood-relative information at multiple temporal extents, let $\mathcal S=\{\sigma_1,\ldots,\sigma_M\}$ denote Gaussian scales and $G^\sigma$ the corresponding row-normalized temporal kernel. The difference $(G^\sigma-I)H^f$ subtracts each position's representation from its Gaussian-weighted neighborhood average. Concatenating these differences gives a multiscale residual:
\begin{equation}
 \Delta_{\mathcal S}(H^f)=W_R\operatorname{Concat}_{\sigma\in\mathcal S}
 \!\left[(G^\sigma-I)H^f\right].
 \label{eq:temporal_difference}
\end{equation}
We add this bounded update to the frame representations:
\begin{equation}
 F=P_v\!\left(\mathcal N\!\left[H^f+B_\epsilon(\Delta_{\mathcal S}(H^f))\right]\right).
 \label{eq:fine_reuse}
\end{equation}
The clip-context branch produces $C=P_v(H^c)$, providing temporal context over interval-averaged features. Both temporal branches share $P_v$ with the detail-preserving branch. Gaussian kernel details are provided in the supplementary material.

\begin{table*}[t]
\centering
\definecolor{ForestGreen}{RGB}{0,100,45}
\definecolor{GainGreen}{RGB}{71,181,118}
\definecolor{GainInk}{RGB}{0,73,38}
\caption{Cross-domain retrieval performance across ActivityNet Captions (Act), TVR, and Charades-STA (Cha). $A\!\rightarrow\!B$ denotes training on source dataset $A$ and evaluating on target dataset $B$. MS-SL, GMMFormer, GMMFormer v2, and MSC results are cited from TF-PRVR~\cite{kim2026tfprvr}. AMDNet, HLFormer, and Holmes are evaluated here using one training-based checkpoint per dataset without target-domain tuning. Among training-based methods, the best and second-best results are bolded and \underline{underlined}, with \textcolor{ForestGreen}{$\Delta$Gain} indicating our improvement over the strongest training-based baseline.}
\label{tab:crossdomain-main}
\fontsize{8}{9.5}\selectfont
\setlength{\tabcolsep}{2.5pt}
\renewcommand{\arraystretch}{1.00}
\begin{tabular*}{\textwidth}{@{\extracolsep{\fill}}l*{12}{c}@{}}
\toprule
 & \multicolumn{4}{c}{Target: ActivityNet Captions} & \multicolumn{4}{c}{Target: TVR} & \multicolumn{4}{c}{Target: Charades-STA}\\
\cmidrule(lr){2-5}\cmidrule(lr){6-9}\cmidrule(lr){10-13}
Method & \multicolumn{2}{c}{TVR$\rightarrow$Act} & \multicolumn{2}{c}{Cha$\rightarrow$Act} & \multicolumn{2}{c}{Act$\rightarrow$TVR} & \multicolumn{2}{c}{Cha$\rightarrow$TVR} & \multicolumn{2}{c}{Act$\rightarrow$Cha} & \multicolumn{2}{c}{TVR$\rightarrow$Cha}\\
\cmidrule(lr){2-3}\cmidrule(lr){4-5}\cmidrule(lr){6-7}\cmidrule(lr){8-9}\cmidrule(lr){10-11}\cmidrule(lr){12-13}
 & R@1 & SumR & R@1 & SumR & R@1 & SumR & R@1 & SumR & R@1 & SumR & R@1 & SumR\\
\midrule
Frozen CLIP & 15.4 & 173.0 & 15.4 & 173.0 & 16.0 & 164.9 & 16.0 & 164.9 & 2.0 & 73.3 & 2.0 & 73.3\\
\midrule
\rowcolor[rgb]{0.90,0.96,0.91}
\multicolumn{13}{l}{\textbf{Training-Free Methods}}\\
TF-PRVR~\cite{kim2026tfprvr} & 17.5 & 193.9 & 17.5 & 193.9 & 18.0 & 178.3 & 18.0 & 178.3 & 2.6 & 80.8 & 2.6 & 80.8\\
\midrule
\rowcolor[rgb]{0.90,0.96,0.91}
\multicolumn{13}{l}{\textbf{Training-Based Methods}}\\
MS-SL~\cite{dong2022prvr} & 6.9 & 112.3 & 0.4 & 23.8 & 3.8 & 68.5 & 0.3 & 22.4 & 0.8 & 42.1 & 1.3 & 39.8 \\
GMMFormer~\cite{wang2024gmm} & 7.2 & 116.1 & 0.4 & 26.1 & 4.1 & 71.8 & 0.4 & 23.7 & 0.9 & 44.5 & 1.5 & 42.6 \\
GMMFormer v2~\cite{wang2024gmmv2} & \underline{8.1} & 123.7 & 0.6 & 27.6 & 4.6 & 75.6 & 0.5 & 24.9 & 1.0 & 45.8 & 1.6 & 44.2 \\
MSC~\cite{moon2025msc} & 8.0 & \underline{123.8} & \underline{0.7} & \underline{28.1} & \underline{4.9} & \underline{77.4} & 0.5 & \underline{25.6} & 1.1 & \underline{47.7} & \underline{1.9} & 47.4 \\
AMDNet~\cite{song2025amd} & 2.0 & 36.5 & 0.3 & 17.0 & 3.1 & 60.6 & 0.4 & 18.8 & \underline{1.2} & 44.5 & 0.6 & 49.1 \\
HLFormer~\cite{li2025hlformer} & 5.5 & 99.8 & 0.5 & 19.0 & 3.8 & 69.5 & 0.4 & 21.1 & 1.0 & 46.2 & 1.7 & 63.6 \\
Holmes~\cite{li2026holmes} & 5.8 & 101.7 & 0.5 & 21.9 & 3.5 & 65.0 & \underline{0.6} & 23.3 & 0.9 & 46.3 & 1.7 & \underline{66.6} \\
\rowcolor[rgb]{0.93,0.95,0.97}
\prefername{} (ours) & \textbf{14.4} & \textbf{169.5} & \textbf{16.6} & \textbf{181.5} & \textbf{18.0} & \textbf{175.5} & \textbf{16.9} & \textbf{169.4} & \textbf{2.7} & \textbf{77.0} & \textbf{2.7} & \textbf{78.0} \\
\textcolor{ForestGreen}{$\Delta$Gain} & \cellcolor{GainGreen!8!white}\textcolor{GainInk}{\textbf{+6.3}} & \cellcolor{GainGreen!24!white}\textcolor{GainInk}{\textbf{+45.7}} & \cellcolor{GainGreen!12!white}\textcolor{GainInk}{\textbf{+15.9}} & \cellcolor{GainGreen!70!white}\textcolor{GainInk}{\textbf{+153.4}} & \cellcolor{GainGreen!11!white}\textcolor{GainInk}{\textbf{+13.1}} & \cellcolor{GainGreen!47!white}\textcolor{GainInk}{\textbf{+98.1}} & \cellcolor{GainGreen!12!white}\textcolor{GainInk}{\textbf{+16.3}} & \cellcolor{GainGreen!66!white}\textcolor{GainInk}{\textbf{+143.8}} & \cellcolor{GainGreen!6!white}\textcolor{GainInk}{\textbf{+1.5}} & \cellcolor{GainGreen!17!white}\textcolor{GainInk}{\textbf{+29.3}} & \cellcolor{GainGreen!5!white}\textcolor{GainInk}{\textbf{+0.8}} & \cellcolor{GainGreen!10!white}\textcolor{GainInk}{\textbf{+11.4}} \\
\bottomrule
\end{tabular*}
\end{table*}

\subsection{Complementary Matching and Optimization}
\label{sec:method_training}

\noindent\textbf{Integrating detail and temporal relevance.}
A relevant moment may occupy only a small part of a video, so averaging over all positions can dilute its evidence. We therefore use the strongest query correspondence. Content queries give $s_D=\frac{1}{K_c}\sum_{s=1}^{K_c}\max_i d(q_s,D_i)$, while the sentence query gives $s_F=\max_i d(q,F_i)$ and $s_C=\max_j d(q,C_j)$, with cosine similarity $d(a,b)=\mathcal N(a)^\top\mathcal N(b)$. We combine these scores as
\begin{equation}
 S(Q,V)=\lambda_Fs_F+\lambda_Ds_D+\lambda_Cs_C.
 \label{eq:retrieval_score}
\end{equation}
Averaging content-query scores keeps $s_D$ on the same cosine-similarity scale. Nonnegative weights sum to one and remain fixed across datasets and cross-domain evaluation.

\noindent\textbf{Training objective.}
Different descriptions can refer to distinct content within the same video, so retaining frame-level details calls for a training objective that accommodates these positives. We use balanced independent-positive contrast (BPC) to avoid competition among them and balance negative videos regardless of caption count. Let $\mathcal C_v$ contain the descriptions paired with video $v$, $n_v=|\mathcal C_v|$, and $z_{qv}=S(Q_q,V_v)/\tau$ with learned temperature $\tau$. We define
\begin{align}
 N_v&=\sum_{u\ne v}\frac{1}{n_u}\sum_{r\in\mathcal C_u}e^{z_{rv}},\\
 \ell(q,v)&=-\log\frac{e^{z_{qv}}}{e^{z_{qv}}+N_v}.
 \label{eq:bpc}
\end{align}
Other positives are excluded from the denominator, and each negative video carries unit prior weight. Averaging $\ell(q,v)$ within videos and then across the batch gives $\mathcal L_{v\to t}$. With the original text-to-video cross-entropy, $\mathcal L_{\rm BPC}=\tfrac12(\mathcal L_{t\to v}+\mathcal L_{v\to t})$. The total objective is
\begin{equation}
 \mathcal L=\mathcal L_{\rm BPC}
 +\lambda_{\rm rel}\mathcal L_{\rm rel}
 +\lambda_{\rm hard}\mathcal L_{\rm hard}.
 \label{eq:full_objective}
\end{equation}
Text-relation regularization $\mathcal L_{\rm rel}$~\cite{moon2025msc} preserves pretrained distance and angle relations. For mined query--negative-video pairs $\mathcal P_H$, define $\delta_{ij}=S(Q_i,V_j)-S(Q_i,V_{\pi(i)})$, where $\pi(i)$ identifies the paired video. We use a weighted margin-ranking objective~\cite{faghri2018vse}:
\begin{equation}
 \mathcal L_{\rm hard}=\frac{1}{|\mathcal P_H|}
 \sum_{(i,j)\in\mathcal P_H}w_{ij}[m_{ij}+\delta_{ij}]_+,
 \label{eq:hard_ranking}
\end{equation}
where $[z]_+=\max(0,z)$. We reduce the weights $w_{ij}$ and margins $m_{ij}$ for potentially ambiguous pairs. Loss parameters, ambiguity detection, schedules, and auxiliary-loss ablations are detailed in the supplement.

\begingroup
\makeatletter
\renewcommand\paragraph{\@startsection{paragraph}{4}{\z@}{1.2ex plus .3ex minus .2ex}{-1em}{\normalfont\normalsize\bfseries}}
\makeatother
\section{Experiments}
\label{sec:experiments}

\subsection{Experimental Setup}

\paragraph{Datasets and metrics.}
We evaluate \prefername{} on four PRVR benchmarks: TVR~\cite{lei2020tvr}, ActivityNet Captions~\cite{krishna2017activitynet}, Charades-STA~\cite{gao2017tall}, and QVHighlights~\cite{lei2021qvh}, covering television scenes, diverse human activities, indoor daily activities, and vlog/news videos. For each query, we rank videos in the benchmark's full evaluation gallery. We report R@$K$ for $K\in\{1,5,10,100\}$ and use their sum (SumR) as the overall retrieval metric. We assess both in-domain retrieval and cross-domain transfer, and provide dataset statistics, evaluation splits, and model selection protocols in the supplementary material.

\paragraph{Implementation Details.}
We use frozen CLIP ViT-L/14 frame and text features on TVR, ActivityNet Captions, and Charades-STA. On QVHighlights, the CLIP+SlowFast protocol with independently initialized input projections does not preserve CLIP's pretrained image--text alignment at initialization, conflicting with our goal of retaining pretrained semantics. We therefore adopt CLIP-only inputs from frozen CLIP ViT-B/32 encoders, following the backbone choice of ProPy~\cite{pan2025propy} and ITA~\cite{seong2026ita}. On QVHighlights, we apply CLIP's frozen text projection to token features and use the corresponding projected EOS features as sentence inputs. The aligned 512-dimensional retrieval inputs are normalized and zero-padded to 768 dimensions, without trainable input projections. We use 128 sampled frame positions and 32 clip bins. Detail matching is performed in a shared 768-dimensional representation space using four sentence-guided content queries. The architecture and score weights are shared across datasets. For the main retrieval comparisons, we optimize the model with AdamW using batches of 128 videos and their associated descriptions. We train for at most 60 epochs with an early-stopping patience of 10 epochs, and report averages over three independent runs. We provide the remaining architectural settings, dataset-specific learning rates, training schedules, and loss hyperparameters in the supplementary material.\looseness=-1

\subsection{Comparison with the State-of-the-Art}
\label{sec:mainresults}

\begin{table*}[t]
\centering
\caption{In-domain retrieval performance across four benchmarks. Our method uses frozen CLIP features on all four datasets. Baseline results are taken from the cited publications or their reported reproductions, as indicated by the citations and footnotes. Bold and \underline{underlined} numbers denote the best and second-best fixed-feature results. ``---'' indicates unavailable results.}
\label{tab:main}
\label{tab:literature}
\fontsize{7.5}{10}\selectfont
\setlength{\tabcolsep}{1pt}
\renewcommand{\arraystretch}{1.00}
\begin{tabular}{@{}l*{5}{c}@{\hspace{7pt}}*{5}{c}@{\hspace{7pt}}*{5}{c}@{\hspace{7pt}}*{5}{c}@{}}
\toprule
Method & \multicolumn{5}{c}{ActivityNet Captions} & \multicolumn{5}{c}{Charades-STA} & \multicolumn{5}{c}{TVR} & \multicolumn{5}{c}{QVHighlights} \\
\cmidrule(lr){2-6}\cmidrule(lr){7-11}\cmidrule(lr){12-16}\cmidrule(lr){17-21}
 & R@1 & R@5 & R@10 & R@100 & SumR & R@1 & R@5 & R@10 & R@100 & SumR & R@1 & R@5 & R@10 & R@100 & SumR & R@1 & R@5 & R@10 & R@100 & SumR \\
\midrule
Frozen CLIP & 15.4 & 34.0 & 45.0 & 78.6 & 173.0 & 2.0 & 8.1 & 13.7 & 49.6 & 73.3 & 16.0 & 32.5 & 41.1 & 75.3 & 164.9 & \underline{31.7} & \underline{56.1} & \underline{67.1} & 94.7 & \underline{249.6} \\
\midrule
\rowcolor[rgb]{0.90,0.96,0.91}
\multicolumn{21}{l}{\textbf{Training-Free Methods}}\\
TF-PRVR~\cite{kim2026tfprvr} & 17.5 & 35.1 & \underline{55.7} & 85.6 & 193.9 & 2.6 & 9.1 & 15.5 & 53.6 & 80.8 & 18.0 & 35.8 & 45.4 & 79.1 & 178.3 & 23.9 & 47.5 & 57.6 & 89.5 & 218.5 \\
\midrule
\rowcolor[rgb]{0.90,0.96,0.91}
\multicolumn{21}{l}{\textbf{Training-Based Methods}}\\
\multicolumn{21}{l}{\quad\emph{Encoder-Adaptation Methods}}\\
DGL-MIL~\cite{pan2025propy}$^{\ddagger}$ & 10.5 & 26.4 & 40.5 & 77.4 & 154.8 & 1.4 & 5.3 & 9.2 & 40.6 & 56.5 & 17.5 & 38.2 & 51.1 & 87.5 & 194.3 & --- & --- & --- & --- & --- \\
ProPy~\cite{pan2025propy} & 14.9 & 34.9 & 47.5 & 82.7 & 180.0 & 2.6 & 8.7 & 14.8 & 50.4 & 76.5 & 22.4 & 45.0 & 55.9 & 89.5 & 212.8 & 37.4 & 65.6 & 76.1 & 96.5 & 275.5 \\
ITA~\cite{seong2026ita} & 19.2 & 41.7 & 54.4 & 86.1 & 201.4 & 3.5 & 10.6 & 16.8 & 56.5 & 87.4 & 25.3 & 49.2 & 59.8 & 90.5 & 224.7 & 39.8 & 67.2 & 78.0 & 96.8 & 281.9 \\
\cmidrule(lr){1-21}
\multicolumn{21}{l}{\quad\emph{Fixed-Feature Methods}}\\
AMDNet~\cite{song2025amd} & 14.0 & 36.3 & 49.9 & 84.2 & 184.5 & 2.1 & 7.8 & 13.9 & 57.2 & 81.1 & 27.7 & 52.3 & 63.3 & 92.3 & 235.6 & 17.4 & 40.8 & 55.0 & 93.4 & 206.6 \\
MS-SL~\cite{dong2022prvr} & 14.7 & 37.1 & 50.4 & 84.6 & 186.7 & \underline{3.4} & 11.5 & 18.7 & 62.5 & 96.0 & 31.9 & 57.6 & 67.7 & 93.8 & 251.0 & 20.4 & 46.7 & 60.7 & 94.6 & 222.5 \\
GMMFormer~\cite{wang2024gmm} & 15.2 & 37.7 & 50.5 & 83.7 & 187.1 & 2.7 & 10.5 & 16.7 & 59.4 & 89.3 & 29.8 & 54.2 & 64.6 & 92.5 & 241.1 & 18.2 & 43.7 & 56.7 & 92.5 & 211.1 \\
BGM-Net~\cite{yin2024bgm} & 15.6 & 37.9 & 51.3 & 85.4 & 190.3 & 3.0 & 11.8 & 18.2 & 63.7 & 96.7 & 31.1 & 56.3 & 66.5 & 93.8 & 247.7 & 20.6 & 46.3 & 58.8 & 94.0 & 219.7 \\
ARL~\cite{cho2025arl} & 15.3 & 38.4 & 51.5 & 85.2 & 190.4 & --- & --- & --- & --- & --- & 34.6 & \underline{60.4} & \underline{70.7} & 94.4 & \underline{260.1} & --- & --- & --- & --- & --- \\
ProtoPRVR~\cite{moon2025proto} & 16.0 & 38.8 & 52.4 & 85.1 & 192.3 & --- & --- & --- & --- & --- & \underline{34.7} & 60.0 & 70.1 & 94.4 & 259.2 & 22.6 & 48.8 & 61.3 & 93.9 & 226.6 \\
GMMFormer v2~\cite{wang2024gmmv2}$^{\dagger}$ & 17.1 & 40.6 & 53.7 & 85.5 & 196.9 & 3.1 & 11.6 & 18.2 & 61.4 & 94.2 & 34.0 & 59.7 & 69.8 & 94.5 & 258.1 & 21.7 & 48.0 & 60.5 & 95.0 & 225.2 \\
HLFormer~\cite{li2025hlformer}$^{\ast}$ & 17.4 & 41.1 & 54.4 & 85.6 & 198.5 & 3.1 & 10.8 & 18.7 & 62.4 & 95.1 & 33.9 & 59.4 & 69.3 & 94.3 & 256.9 & --- & --- & --- & --- & --- \\
Holmes~\cite{li2026holmes}$^{\ast}$ & 17.6 & 41.5 & 54.5 & 85.8 & 199.5 & 3.3 & 11.5 & 18.6 & \underline{63.9} & 97.3 & 33.8 & 60.0 & 70.1 & \underline{94.6} & 258.5 & --- & --- & --- & --- & --- \\
MSC~\cite{moon2025msc} & \underline{17.7} & \underline{42.0} & 55.6 & \underline{86.8} & \underline{202.1} & 3.2 & \underline{12.6} & \underline{20.1} & 63.8 & \underline{99.7} & \textbf{35.1} & \textbf{61.6} & \textbf{71.5} & \textbf{94.9} & \textbf{263.1} & 23.9 & 51.5 & 63.7 & \underline{95.5} & 234.6 \\
\rowcolor[rgb]{0.93,0.95,0.97}
\prefername{} (ours) & \textbf{22.7} & \textbf{46.9} & \textbf{59.5} & \textbf{88.4} & \textbf{217.5} & \textbf{4.2} & \textbf{13.4} & \textbf{20.9} & \textbf{65.4} & \textbf{104.0} & 34.3 & 59.2 & 68.4 & 93.8 & 255.7 & \textbf{42.8} & \textbf{71.5} & \textbf{80.1} & \textbf{98.0} & \textbf{292.5} \\
\bottomrule
\end{tabular}
\par\vspace{2pt}
\begin{minipage}{\textwidth}
\fontsize{7.5}{9}\selectfont
$^{\dagger}$Reproduced by~\cite{moon2025msc} using the official released code. $^{\ddagger}$Adapted and evaluated by~\cite{pan2025propy}. $^{\ast}$Reproduced in this work.
\end{minipage}
\end{table*}

\subsubsection{Cross-Domain Comparison}
\label{sec:crossdataset}

We assess cross-domain generalization by training on each of TVR, ActivityNet Captions, and Charades-STA and evaluating directly on the other two. We keep the training-based model, preprocessing, and score weights fixed during target evaluation. We compare \prefername{} with MS-SL~\cite{dong2022prvr}, GMMFormer~\cite{wang2024gmm}, GMMFormer v2~\cite{wang2024gmmv2}, MSC~\cite{moon2025msc}, AMDNet~\cite{song2025amd}, HLFormer~\cite{li2025hlformer}, and Holmes~\cite{li2026holmes} across all six directions in Table~\ref{tab:crossdomain-main}.

\begin{figure}[!t]
\centering
\includegraphics[width=\columnwidth]{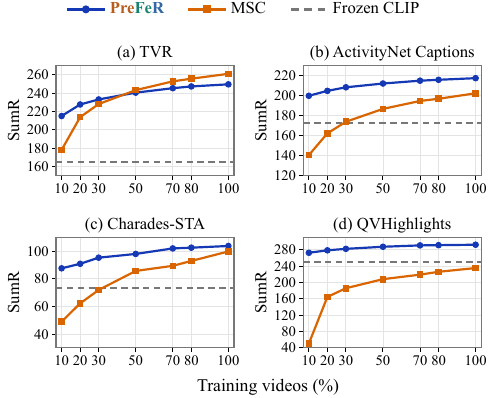}
\caption{Data efficiency on four benchmarks, measured by SumR with 10--100\% of the training videos. Dashed lines denote the frozen CLIP reference.}
\label{fig:scaling}
\end{figure}

\prefername{} achieves the highest R@1 and SumR among the training-based methods across all six transfer directions. Its advantage is particularly pronounced when transferring from Charades-STA to ActivityNet and TVR. This gap suggests that our model retains semantic distinctions beyond those emphasized by the source training distribution. Our model also exceeds frozen CLIP in R@1 and SumR across multiple transfer directions, indicating that task-specific learning can improve retrieval while retaining cross-domain transferability.

\subsubsection{In-Domain Comparison}
\label{sec:indomain}

Table~\ref{tab:main} presents the in-domain retrieval results on four benchmarks. \prefername{} achieves the highest SumR among fixed-feature methods on ActivityNet, Charades-STA, and QVHighlights. Rather than relying solely on pretrained alignment, our model combines fine-grained semantic matching with learned temporal context to better capture query-relevant video content. On TVR, our model obtains a SumR of 255.7. Together with the cross-domain results, these findings suggest that preserving pretrained semantics and learning task-specific information can be complementary, supporting both in-domain retrieval and generalization to unseen datasets.

We additionally evaluate score fusion of MSC and frozen CLIP across multiple fusion weights. PreFeR achieves higher SumR on most benchmarks, with full comparisons provided in the supplementary material.

\begin{figure*}[t]
\centering
\includegraphics[width=0.82\textwidth]{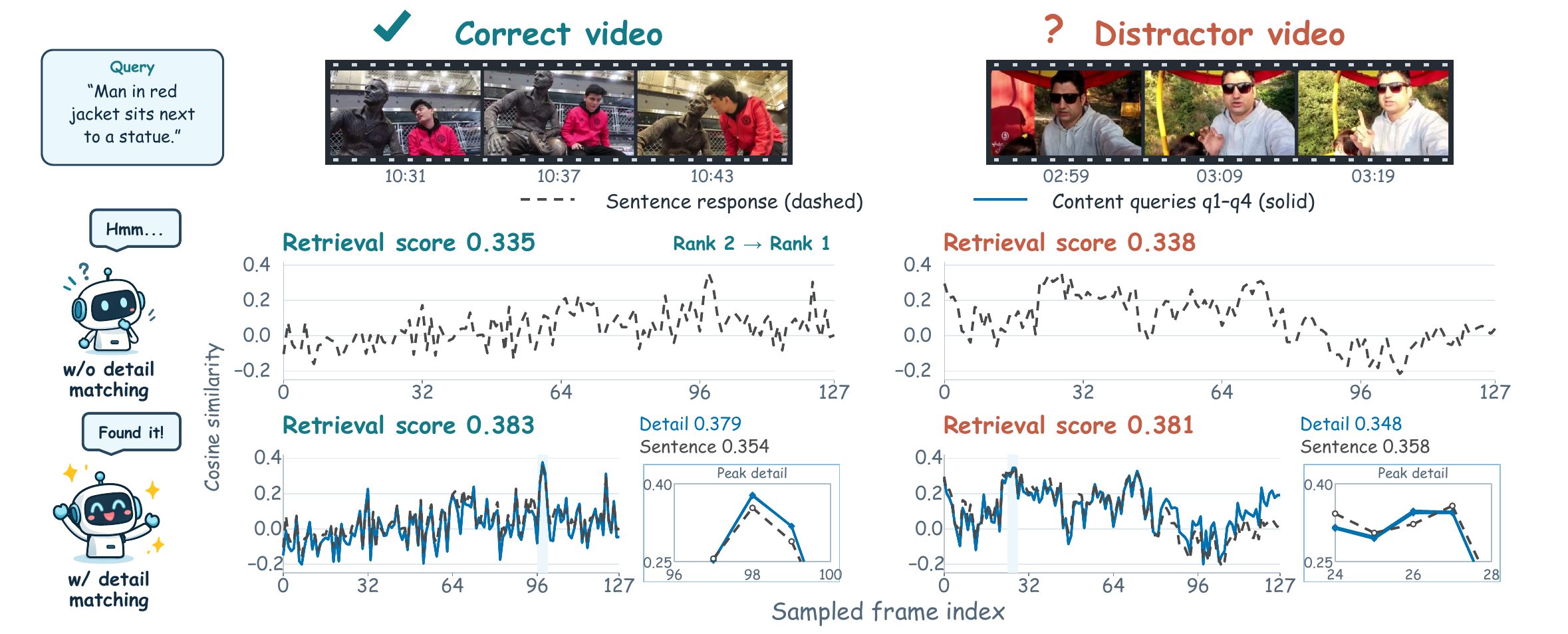}
\caption{Effect of detail matching on a challenging QVHighlights query. Dashed and solid curves depict frame-level similarities for the sentence and content-query representations, with local peaks magnified in the insets. By amplifying fine-grained visual evidence at the target moment, detail matching boosts the overall retrieval score of the correct video above the distractor.}
\label{fig:reuse-case-analysis}
\end{figure*}

\subsection{Retrieval under Limited Supervision}
\label{sec:scaling}

\paragraph{Protocol.}
Limited supervision tests how effectively our model builds on pretrained knowledge when task-specific examples are scarce. We compare \prefername{} and MSC on four benchmarks, varying the training fraction from 10\% to 100\%. Both methods use the same training fraction and evaluation gallery.

\paragraph{Results.}
Figure~\ref{fig:scaling} shows that \prefername{} is particularly effective when supervision is limited. On TVR, this advantage is strongest at low training fractions, while MSC benefits more from additional supervision and leads at higher training fractions. The pattern is consistent with TVR's recurring visual contexts across six television shows~\cite{lei2020tvr}, which can favor task-specific adaptation with abundant supervision. \prefername{}'s detail-preserving branch keeps pretrained frame semantics available for matching, while its temporal branches learn complementary context from the available video--text pairs. Beyond TVR, \prefername{} consistently outperforms MSC on ActivityNet, Charades-STA, and QVHighlights across the evaluated training fractions.

\subsection{Analysis of Pretrained Feature Preservation}
\label{sec:reuse-analysis}

\paragraph{Semantic structure preservation.}
To examine how feature preservation maintains pretrained visual relationships, we measure agreement using Spearman correlation and cross-video neighborhood retention. The analysis includes 1,345 query-defined events from 472 QVHighlights validation videos. The detail-preserving branch achieves a correlation of 0.968 and retains 83.74\% of Frozen CLIP's top-10 event neighbors, compared with 0.459 and 30.70\% for MSC. Figure~\ref{fig:reference-neighborhoods} shows that CLIP's cross-video semantic clusters remain coherent after adaptation. These observations indicate that pretrained semantic relationships remain well preserved at both frame and event levels.

\paragraph{Query--moment correspondence.}
We next test whether pretrained frame-level matches remain accessible after adaptation. For queries whose CLIP similarity peak falls within an annotated relevant interval, we measure how often the adapted representation retains its peak in that interval. Across 737 eligible queries, the detail-preserving and frame-context branches retain 84.63\% and 83.08\% of these matches, compared with 67.29\% for the baseline. Over all 1,343 eligible queries, their peak-hit rates reach 60.36\% and 60.64\%. The results show that preserving visual relationships also maintains access to query-relevant temporal evidence.

\begin{figure}[t]
\centering
{\fontsize{7}{8}\selectfont
\makebox[0.32\columnwidth]{Frozen CLIP}\hfill
\makebox[0.32\columnwidth]{MSC}\hfill
\parbox[b]{0.32\columnwidth}{\centering PreFeR\\detail-preserving branch}\par}
\includegraphics[width=\columnwidth]{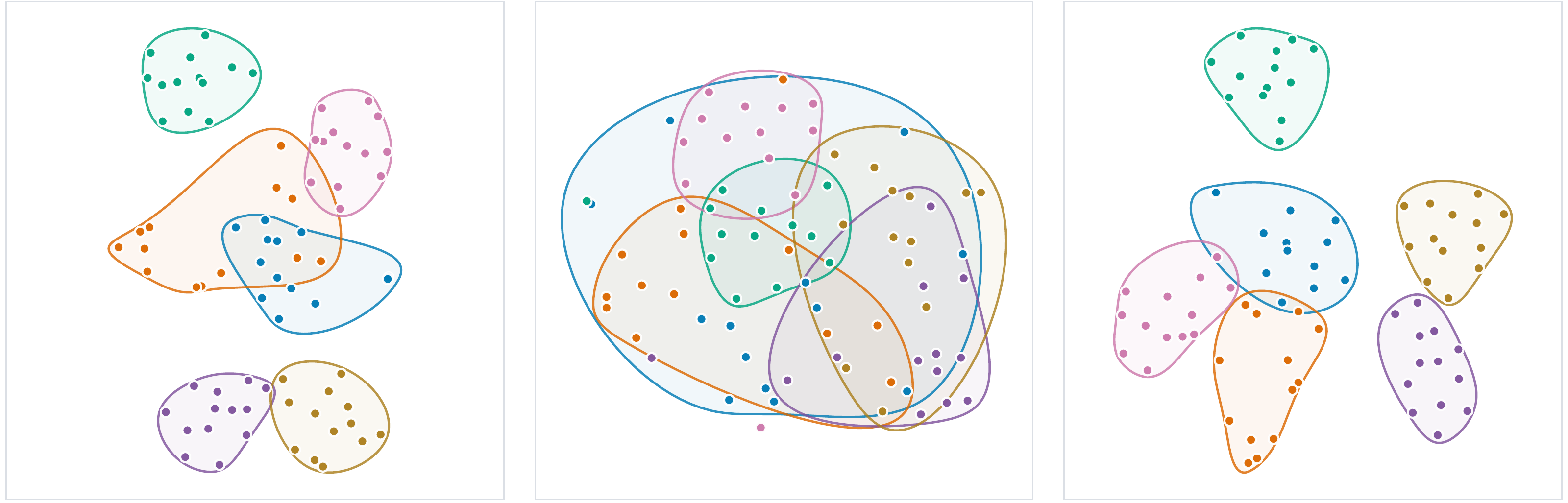}
{\fontsize{6.5}{7.5}\selectfont\setlength{\tabcolsep}{3pt}
\begin{tabular}{lll}
\textcolor[HTML]{007BB5}{$\bullet$} A: Hand tattoo & \textcolor[HTML]{DC6800}{$\bullet$} B: Cabin interview & \textcolor[HTML]{00A580}{$\bullet$} C: Arena\\
\textcolor[HTML]{CD78AB}{$\bullet$} D: Sculpture & \textcolor[HTML]{80539D}{$\bullet$} E: Mouse ears & \textcolor[HTML]{AC801E}{$\bullet$} F: Car display
\end{tabular}\par}
\caption{t-SNE visualization of frame-level semantic preservation. Colors denote six semantic clusters defined in Frozen CLIP, each consisting of a reference frame and its 12 nearest frames retrieved across different videos. While MSC modifies these clusters and erodes the original neighborhood structure, our \prefername{} detail-preserving branch keeps them well separated, faithfully preserving pretrained frame-level semantics.}
\label{fig:reference-neighborhoods}
\end{figure}

\begin{table*}[!t]
\begingroup
\definecolor{FullGreen}{HTML}{E2EFD9}
\definecolor{GroupGray}{HTML}{F2F2F2}
\centering
\fontsize{6.8}{8.6}\selectfont
\setlength{\tabcolsep}{0pt}
\renewcommand{\arraystretch}{1.04}
\begin{tabular}{@{}>{\centering\arraybackslash}m{12pt}>{\raggedright\arraybackslash}m{82pt}*{4}{>{\centering\arraybackslash}m{\dimexpr(\linewidth-94pt)/20-2pt\relax}*{2}{>{\centering\arraybackslash}m{\dimexpr(\linewidth-94pt)/20\relax}}>{\centering\arraybackslash}m{\dimexpr(\linewidth-94pt)/20+2pt\relax}>{\centering\arraybackslash}m{\dimexpr(\linewidth-94pt)/20\relax}}@{}}
\toprule
\multirow{2}{*}{ID} & \multirow{2}{*}{\textbf{Model}} & \multicolumn{5}{c}{\textbf{ActivityNet Captions}} & \multicolumn{5}{c}{\textbf{Charades-STA}} & \multicolumn{5}{c}{\textbf{TVR}} & \multicolumn{5}{c}{\textbf{QVHighlights}}\\
\cmidrule(lr){3-7}\cmidrule(lr){8-12}\cmidrule(lr){13-17}\cmidrule(lr){18-22}
 & & \textbf{R@1} & \textbf{R@5} & \textbf{R@10} & \textbf{R@100} & \textbf{SumR} & \textbf{R@1} & \textbf{R@5} & \textbf{R@10} & \textbf{R@100} & \textbf{SumR} & \textbf{R@1} & \textbf{R@5} & \textbf{R@10} & \textbf{R@100} & \textbf{SumR} & \textbf{R@1} & \textbf{R@5} & \textbf{R@10} & \textbf{R@100} & \textbf{SumR}\\
\midrule\midrule
\rowcolor{FullGreen}
(0) & \textbf{\prefername{} (full)} & \textbf{22.7} & \textbf{46.9} & \textbf{59.5} & \textbf{88.4} & \textbf{217.5} & \textbf{4.2} & \textbf{13.4} & \textbf{20.9} & \textbf{65.4} & \textbf{104.0} & \textbf{34.3} & \textbf{59.2} & \textbf{68.4} & \textbf{93.8} & \textbf{255.7} & \textbf{42.8} & \textbf{71.5} & \textbf{80.1} & \textbf{98.0} & \textbf{292.5}\\
\midrule
\rowcolor{GroupGray}\multicolumn{22}{l}{\textit{Efficacy of Matching Paths}}\\
(1) & \textit{w/o} frame-context path & 22.4 & 46.3 & 58.9 & 88.0 & 215.7 & 4.0 & 12.8 & 20.1 & 64.4 & 101.3 & 32.0 & 56.8 & 66.7 & 93.2 & 248.7 & 42.5 & 70.3 & 79.7 & 98.0 & 290.5\\
(2) & \textit{w/o} detail-preserving path & 22.6 & 46.4 & 59.2 & 88.3 & 216.5 & 4.1 & 13.3 & 20.8 & 65.0 & 103.3 & 32.3 & 57.4 & 67.2 & 93.6 & 250.4 & 42.7 & 71.4 & 80.1 & 98.0 & 292.2\\
(3) & \textit{w/o} clip-context path & 22.0 & 46.3 & 58.8 & 88.1 & 215.2 & 4.0 & 13.5 & 20.6 & 65.0 & 103.2 & 32.0 & 57.4 & 67.4 & 93.5 & 250.3 & 39.2 & 67.1 & 76.7 & 97.4 & 280.4\\
\midrule
\rowcolor{GroupGray}\multicolumn{22}{l}{\textit{Efficacy of Residual Adaptation}}\\
(4) & \textit{w/o} frame-context residual & 20.0 & 42.9 & 55.9 & 87.4 & 206.2 & 2.8 & 11.2 & 18.1 & 62.3 & 94.4 & 29.3 & 54.2 & 64.8 & 92.7 & 241.1 & 38.1 & 68.1 & 77.6 & 97.7 & 281.5\\
(5) & \textit{w/o} clip-context residual & 20.0 & 43.7 & 56.5 & 87.2 & 207.3 & 3.5 & 11.3 & 18.4 & 62.2 & 95.4 & 32.7 & 57.5 & 67.3 & 93.5 & 251.0 & 35.7 & 64.7 & 74.3 & 96.9 & 271.6\\
(6) & \textit{w/o} all residuals & 12.6 & 33.2 & 46.2 & 82.6 & 174.6 & 2.2 & 8.4 & 13.9 & 56.4 & 81.0 & 26.2 & 51.3 & 62.2 & 91.9 & 231.5 & 18.2 & 45.0 & 58.5 & 92.3 & 214.1\\
\midrule
\rowcolor{GroupGray}\multicolumn{22}{l}{\textit{Efficacy of BPC}}\\
(7) & \textit{w/o} BPC & 22.6 & 46.6 & 59.3 & 88.4 & 216.8 & 4.2 & 13.2 & 20.8 & 65.4 & 103.6 & 32.2 & 57.4 & 67.5 & 93.6 & 250.8 & 42.3 & 71.3 & 80.3 & 98.0 & 291.9\\
\bottomrule\bottomrule
\end{tabular}
\par
\endgroup
\caption{Ablation study of \prefername{}.}
\label{tab:ablation-unified}
\label{tab:branch-interventions}
\label{tab:bpc}
\label{tab:residual-ablation}
\end{table*}

\begin{table}[!tb]
\caption{Computational efficiency comparison on TVR and ActivityNet (AN), measured on a single NVIDIA L40 GPU with a training batch size of 128. Training cost includes amortized hard-negative mining and peak GPU memory (GB), and inference cost covers offline gallery indexing and online per-query retrieval latency. M denotes millions of parameters. Bold denotes the lowest cost within each dataset. Detailed profiling protocols are provided in the supplementary material. HLFormer's parameter count varies slightly across datasets because its learned query positional embeddings use dataset-specific maximum query lengths.}
\label{tab:qvh-efficiency}
\centering\fontsize{7.5}{9}\selectfont
\setlength{\tabcolsep}{2pt}
\begin{tabular}{llccccc}
\toprule
\multirow{2}{*}{Data} & \multirow{2}{*}{Method} & \multirow{2}{*}{M} & \multirow{2}{*}{Epoch (s)} & \multicolumn{2}{c}{Inference cost} & \multirow{2}{*}{GB}\\
\cmidrule(lr){5-6}
 & & & & Index (s) & Query (ms) & \\
\midrule
TVR & \prefername{} & \textbf{9.054} & \textbf{163.53} & \textbf{4.423} & \textbf{0.767} & \textbf{2.145}\\
TVR & MSC & 30.661 & 816.51 & 39.928 & 5.239 & 16.364\\
TVR & HLFormer & 28.151 & 560.60 & 55.886 & 5.245 & 11.297\\
TVR & Holmes & 30.495 & 226.30 & 14.959 & 5.220 & 7.997\\
\midrule
AN & \prefername{} & \textbf{9.054} & \textbf{86.50} & \textbf{10.742} & \textbf{1.348} & \textbf{2.079}\\
AN & MSC & 30.661 & 410.54 & 83.544 & 8.889 & 13.219\\
AN & HLFormer & 28.133 & 408.68 & 177.250 & 8.820 & 8.440\\
AN & Holmes & 30.495 & 112.90 & 30.593 & 8.891 & 7.758\\
\bottomrule
\end{tabular}
\end{table}

\paragraph{Fine-grained retrieval disambiguation.}
Figure~\ref{fig:reuse-case-analysis} illustrates how frame-level details support retrieval for a query describing a man in a red jacket next to a statue. Adding detail matching ranks the correct video above the distractor, demonstrating the value of fine-grained semantic evidence alongside action context. The sentence-level and content-query response curves show that content matching strengthens responses at the target moment and contributes to the correct video's retrieval score. This case complements the aggregate analyses by illustrating how fine-grained visual evidence supports matching a specific query.

\subsection{Ablation Studies and Design Analysis}
\label{sec:branches}
\label{sec:encoder-controls}

\paragraph{Contributions of the matching branches.}
We remove each scoring branch to assess how frame-level details and temporal context contribute to retrieval. Using all scoring branches achieves the highest mean SumR among these configurations on all four datasets (Table~\ref{tab:branch-interventions}). On TVR, removing either the frame-context or detail-preserving branch degrades retrieval, with a larger decline when frame context is removed. The two branches provide complementary evidence: detail matching retains frame-level details, while the frame-context branch contextualizes them over time. Removing the clip-context branch has a particularly pronounced effect on QVHighlights, emphasizing the value of broader temporal context for its long videos.

\paragraph{Residual connections.}
Table~\ref{tab:residual-ablation} removes residual connections while retaining the scoring branches. Removing either the frame-context or clip-context residual degrades retrieval performance, with a larger decline for the frame-context residual across multiple datasets. These results highlight the value of residual feature preservation during temporal adaptation.

\paragraph{Temporal enrichment.}
Within the full model, BiLSTM achieves comparable or better retrieval with fewer parameters than UniLSTM and a video Transformer. Bidirectional recurrence provides context from both temporal directions, complementing the detail-preserving branch without requiring a larger temporal encoder. Removing either the residual BiLSTM or the Gaussian contextual update reduces retrieval performance on TVR. These comparisons support temporal enrichment at both sequence and neighborhood scales. Detailed temporal-encoder replacement experiments are provided in the supplementary material.

\paragraph{Effect of BPC.}
Table~\ref{tab:bpc} shows that BPC improves SumR on all four datasets. By excluding other positive descriptions from each positive pair's denominator, BPC accommodates descriptions of distinct moments without making them compete. It also balances negative contributions by video, preventing densely captioned videos from dominating the objective.

We further evaluate branch, residual, and objective ablations across all six transfer directions. Removing any matching branch lowers average SumR, while removing residual connections reduces SumR in every direction. Full results and protocols are provided in the supplementary material.

\subsection{Computational Efficiency}
\label{sec:efficiency}

As shown in Table~\ref{tab:qvh-efficiency}, \prefername{} uses fewer trainable parameters, trains faster, and requires less peak GPU memory than MSC~\cite{moon2025msc}, HLFormer~\cite{li2025hlformer}, and Holmes~\cite{li2026holmes}. Its shared Bi-LSTM and lightweight detail-preserving branch provide temporal adaptation with a compact architecture. Compared with the baselines, the savings span both model fitting and gallery preparation, alongside faster online retrieval. Online query retrieval is $6.83\times$ faster on TVR and $6.59\times$ on ActivityNet, with average per-query latency below 1.5\,ms on both datasets.

\section{Conclusion}
We presented \prefername{}, a framework for partially relevant video retrieval that preserves pretrained frame-level semantics during temporal adaptation. The model combines a dedicated detail-preserving branch with residual temporal enrichment, allowing fine-grained visual details and temporal relationships to jointly inform video ranking. Experiments and analyses show that these complementary representations support effective retrieval under both full and limited supervision, as well as transfer across datasets. Together with efficient training and indexing, these results highlight the value of preserving pretrained semantic evidence when learning transferable PRVR models.

\endgroup

\clearpage
\section*{Supplementary Material}
\raggedbottom
\appendix

\section{Experimental Protocol}\label{sec:supp-protocol}

\paragraph{Evaluation.}
For each text query, we rank every video in the evaluation gallery and count a hit if the paired video appears among the first $K$ results. We report the percentage of queries with a hit for $K\in\{1,5,10,100\}$ and sum these four values to obtain SumR. Table~\ref{tab:data} lists the training and evaluation splits used throughout.
\par\smallskip\noindent\begin{minipage}{\linewidth}\centering
\small
\setlength{\tabcolsep}{4.5pt}
\renewcommand{\arraystretch}{1.20}
\begin{tabular}{@{}lrrrr@{}}
\toprule
 & \multicolumn{2}{c}{Training} & \multicolumn{2}{c}{Evaluation}\\
\cmidrule(lr){2-3}\cmidrule(lr){4-5}
Dataset & Videos & Queries & Videos & Queries\\
\midrule
ActivityNet & 9,043 & 33,721 & 4,430 & 15,753\\
Charades-STA & 5,338 & 12,408 & 1,334 & 3,720\\
TVR & 17,435 & 87,174 & 2,179 & 10,895\\
QVHighlights & 2,214 & 7,218 & 474 & 1,550\\
\bottomrule
\end{tabular}
\captionof{table}{Videos and queries in the released feature splits.}\label{tab:data}
\end{minipage}\par\smallskip

\paragraph{Pretrained inputs.}
For TVR, ActivityNet and Charades-STA, we use frozen CLIP ViT-L/14 frame and text features. For QVHighlights, we directly use the released, precomputed 512-dimensional CLIP ViT-B/32 visual features. To align the text inputs with these visual features, we apply CLIP's frozen text projection to the tokens and use the projected end-of-sequence (EOS) vector for the sentence. We then normalize the aligned QVHighlights features and append 256 zeros to them so that all datasets use 768-dimensional vectors.

\paragraph{Training and model selection.}
We train with AdamW with a weight decay of 0.01 on batches of 128 videos and their descriptions for up to 60 epochs. Table~\ref{tab:recipes} gives the base learning rates and schedules. When using a cosine schedule, we warm up for two epochs and then anneal to 10\% of the base rate. The learned temperature uses one tenth of the base learning rate and no weight decay. We monitor validation SumR with an early-stopping patience of 10 epochs and select the checkpoint with the highest validation SumR.

\par\smallskip\noindent\begin{minipage}{\linewidth}\centering
\small
\setlength{\tabcolsep}{4.5pt}
\renewcommand{\arraystretch}{1.20}
\begin{tabular}{@{}lccc@{}}
\toprule
Dataset & Learning rate & Initial $\tau$ & Schedule\\
\midrule
ActivityNet & $2.5\times10^{-5}$ & 0.02625 & Cosine\\
Charades-STA & $2.5\times10^{-5}$ & 0.035 & Cosine\\
TVR & $5\times10^{-5}$ & 0.035 & Constant\\
QVHighlights & $10^{-4}$ & 0.035 & Constant\\
\bottomrule
\end{tabular}
\captionof{table}{Detailed settings for \prefername{}.}\label{tab:recipes}
\end{minipage}\par\smallskip
\section{Model and Training Details}\label{sec:supp-model}

\paragraph{Temporal sampling.}
To represent brief visual details and events that unfold over longer intervals, we form two sequences from the original pretrained frame features. For the frame sequence $X^f$, we take the midpoint sample from each of 128 equal temporal intervals. For the coarser clip sequence $X^c$, we divide the original timeline into 32 bins, average the normalized features in each bin, and normalize the mean. If a bin is empty, we use its midpoint sample. To capture temporal context at both resolutions, we pass the two sequences through a shared bidirectional LSTM with 384 hidden units in each direction.

\paragraph{Frame refinement.}
To give each frame local context for matching with content queries, the detail-preserving branch applies windowed self-attention to $X^f$. Each frame attends to itself and up to eight sampled positions on either side. The outputs of four 64-dimensional heads form a 256-dimensional vector before projection by $W_D$.

The frame-context branch supports sentence-level matching by comparing each Bi-LSTM-enriched frame in $H^f$ with its surroundings at several temporal scales. To incorporate information from nearby frames, we form an average using Gaussian weights derived from the normalized frame positions $p_i$. At scale $\sigma\in\{1/64,1/16,1/4\}$, the weights are
\begin{equation}
G^{\sigma}_{ij}=\frac{\exp[-(p_i-p_j)^2/(2\sigma^2)]}{\sum_k\exp[-(p_i-p_k)^2/(2\sigma^2)]}.
\end{equation}
A smaller $\sigma$ concentrates the average on nearby positions, while a larger $\sigma$ gives more weight to distant positions. The projection $W_R$ reduces the concatenated neighborhood differences to 768 dimensions. To limit how much each update can change its input, both branches use the smooth residual bound $B_\epsilon$ with $\epsilon=0.25$.

\paragraph{Shared mappings.}
The visual branches share $P_v(z)=2(z+A_vz)$, and the queries share $P_q(z)=2(z+A_qz)$, where $A_v$ and $A_q$ are bias-free $768\times768$ linear maps. To preserve the pretrained features at the start of training, we initialize $A_v,A_q$ and the residual projections $W_H,W_R,W_D,W_T,W_S$ to zero.

\paragraph{Query--video matching.}
Algorithm~\ref{alg:matching} shows how we combine local details and temporal context to score a query--video pair. We cache the three visual sequences once per gallery video and reuse them across queries. Taking a separate maximum for each content query lets an object and an action in the same description match different frames.

\smallskip
\noindent\begin{minipage}{\linewidth}
\small
\refstepcounter{algorithm}\label{alg:matching}
\hrule
\vspace{2pt}
\textbf{Algorithm~\thealgorithm}\quad \prefername{} query--video matching\par
\vspace{2pt}
\hrule
\vspace{3pt}
\textbf{Input} Frame and clip sequences $X^f,X^c$, valid token features $T$, and the EOS feature $e$.\\
\textbf{Output} Matching score $S(Q,V)$.
\begin{enumerate}[label=\arabic*.,leftmargin=1.6em,topsep=3pt,itemsep=1pt,parsep=0pt]
\item[] \textbf{Encode the video}
\item $\Delta_D \gets W_D\operatorname{Attn}_{\mathrm{win}}(X^f)$
\item $D\gets P_v\bigl(\mathcal N[X^f+B_\epsilon(\Delta_D)]\bigr)$
\item $H^g\gets \mathcal N[X^g+W_H\operatorname{BiLSTM}(X^g)]$ for $g\in\{f,c\}$
\item $\Delta_F\gets W_R\operatorname{Concat}_{\sigma}[(G^\sigma-I)H^f]$
\item $F\gets P_v\bigl(\mathcal N[H^f+B_\epsilon(\Delta_F)]\bigr)$, $C\gets P_v(H^c)$
\item[] \textbf{Encode the query}
\item Form $u$ from $e$ and a token summary (main paper, Eq.~3), then set $q\gets P_q(u)$.
\item Pool $T$ with four anchors using $\tau_c=1/8$ to obtain $b_1,\ldots,b_4$ (main paper, Eq.~2).
\item $q_s\gets P_q\bigl(\mathcal N[b_s+W_S(u-b_s)]\bigr)$ for $s=1,\ldots,4$
\item[] \textbf{Score the pair}
\item $s_F\gets\max_i d(q,F_i)$,\quad $s_C\gets\max_j d(q,C_j)$
\item $s_D\gets \tfrac{1}{4}\sum_{s=1}^{4}\max_i d(q_s,D_i)$
\item \textbf{return} $0.375\,s_F+0.125\,s_D+0.5\,s_C$
\end{enumerate}
$\mathcal N$ is vector-wise $\ell_2$ normalization and $d$ is cosine similarity.\par
\vspace{2pt}
\hrule
\end{minipage}\par

\paragraph{Balanced independent-positive contrast.}
To train the matching scores when videos have different numbers of captions, we average caption losses within each video before averaging across videos. For a batch of $B$ videos, let $\mathcal C_v$ be the set of $n_v$ captions paired with video $v$. We write $z_{qv}=S(Q_q,V_v)/\tau$, where $\tau$ is the learned temperature. The two directions of the contrastive loss are
\begin{equation}
\begin{aligned}
\mathcal L_{t\to v}
 &= -\frac{1}{B}\sum_v\frac{1}{n_v}\sum_{q\in\mathcal C_v}
    \log\frac{e^{z_{qv}}}{\sum_u e^{z_{qu}}},\\
N_v &= \sum_{u\ne v}\frac{1}{n_u}\sum_{r\in\mathcal C_u}e^{z_{rv}},\\
\mathcal L_{v\to t}
 &= \frac{1}{B}\sum_v\frac{1}{n_v}\sum_{q\in\mathcal C_v}
    \log(1+N_v e^{-z_{qv}}).
\end{aligned}
\end{equation}
In the video-to-text direction, each positive competes only with captions from other videos in $N_v$. The weights in $N_v$ sum to one per negative video. We average the directions as $\mathcal L_{\rm BPC}=(\mathcal L_{t\to v}+\mathcal L_{v\to t})/2$.

In Eq.~(11) of the main paper, we set $\lambda_{\rm rel}=1$ for all datasets and $\lambda_{\rm hard}=2$ for QVHighlights and $1$ for the other three datasets.

\paragraph{Text-relation loss.}
To preserve relationships among queries, we follow \href{https://papers.neurips.cc/paper_files/paper/2025/hash/219fff383919781d4c10723aea98c58e-Abstract-Conference.html}{Moon et~al.\ (MSC, 2025)} and match pairwise distances and triplet angles in the learned sentence embeddings to those in frozen, normalized CLIP EOS features. The smooth-$\ell_1$ losses for distance and angle have weights 15 and 30, respectively. We divide Euclidean distances by the mean nonzero distance in each space. Angles use the cosine between two differences from a shared anchor, set to zero if either difference is zero. On QVHighlights, the teacher uses the 512-dimensional EOS features before text projection.

\paragraph{Hard-negative mining and ranking.}
We refresh the hard-negative pool every five epochs starting at epoch 3. For each anchor video, we keep the 32 other videos with the largest score gaps. For each candidate, we subtract the positive score from the candidate score for every caption of the anchor and take the largest difference. Each batch uses 64 anchors and up to 64 mined neighbors, with unused videos filling any gaps. The margin loss~\cite{faghri2018vse} uses each query's four highest-scoring in-batch negatives.

To identify ambiguous negatives, we compute two commonness scores~\cite{cho2025arl} using dot products. We compare the frozen query with the video-balanced mean of normalized training frames and the candidate's mean frame vector with the mean training query. When both scores exceed their training-set 75th percentiles and the frozen CLIP frame-match gap (negative minus positive) is at least $-0.02$, we lower the margin from 0.2 to 0.1 and the weight from 1 to 0.25.

\section{Detailed In-Domain Retrieval Results}\label{sec:supp-retrieval}

To assess how sensitive the in-domain results are to the training seed, we report recall and SumR for each of the three runs in Table~\ref{tab:full-runs}. On every dataset, the highest and lowest SumR differ by less than 0.52 points. Moreover, all three runs exceed the best fixed-feature baseline SumR in Table~2 of the main paper on ActivityNet, Charades-STA and QVHighlights.

To see whether combining existing scores can reproduce these gains, we compare \prefername{} with score fusion between MSC and frozen CLIP. In Table~\ref{tab:fusion}, the best tested fusion gives equal weight to both scores on Charades-STA and TVR, while it gives more weight to frozen CLIP on ActivityNet and QVHighlights. With each dataset's best fusion as the reference, \prefername{} still scores higher on ActivityNet, Charades-STA and QVHighlights. The largest gain is 12.5 SumR points on QVHighlights.

\begin{table*}[!t]
\centering
\begin{minipage}[t]{\columnwidth}\vspace{0pt}
\centering
\footnotesize
\setlength{\tabcolsep}{2.8pt}
\renewcommand{\arraystretch}{0.98}
\begin{tabular}{@{}lrrrrr@{}}
\toprule
Dataset & R@1 & R@5 & R@10 & R@100 & SumR\\
\midrule
ActivityNet & 22.739 & 46.956 & 59.335 & 88.428 & 217.457\\
 & 22.631 & 46.905 & 59.525 & 88.358 & 217.419\\
 & 22.821 & 46.855 & 59.563 & 88.351 & 217.590\\
Mean & 22.730 & 46.905 & 59.474 & 88.379 & 217.489\\
\midrule
Charades-STA & 4.167 & 13.280 & 20.833 & 65.618 & 103.898\\
 & 4.220 & 13.495 & 21.022 & 65.538 & 104.274\\
 & 4.194 & 13.575 & 20.860 & 65.134 & 103.763\\
Mean & 4.194 & 13.450 & 20.905 & 65.430 & 103.978\\
\midrule
TVR & 34.511 & 59.330 & 68.095 & 93.740 & 255.677\\
 & 33.970 & 59.440 & 68.508 & 93.722 & 255.640\\
 & 34.511 & 58.935 & 68.655 & 93.795 & 255.897\\
Mean & 34.331 & 59.235 & 68.420 & 93.752 & 255.738\\
\midrule
QVHighlights & 42.774 & 71.742 & 80.000 & 97.935 & 292.452\\
 & 42.839 & 71.484 & 80.323 & 98.000 & 292.645\\
 & 42.903 & 71.355 & 80.065 & 98.000 & 292.323\\
Mean & 42.839 & 71.527 & 80.129 & 97.978 & 292.473\\
\bottomrule
\end{tabular}
\caption{In-domain recall and SumR for \prefername{}. Each block lists three runs followed by their mean.}\label{tab:full-runs}
\end{minipage}\hfill%
\begin{minipage}[t]{\columnwidth}\vspace{0pt}
\centering
\small
\setlength{\tabcolsep}{4pt}
\renewcommand{\arraystretch}{1.13}
\begin{tabular}{@{}lrrrr@{}}
\toprule
$\alpha$ & ActivityNet & Charades-STA & TVR & QVHighlights\\
\midrule
0.00 & 172.97 & 73.33 & 164.92 & 249.61\\
0.10 & 200.94 & 92.58 & 221.68 & 277.48\\
0.25 & 213.15 & 101.61 & 254.96 & 280.00\\
0.50 & 212.96 & 103.52 & \textbf{263.86} & 261.42\\
0.75 & 207.81 & 101.53 & 263.25 & 245.94\\
0.90 & 204.30 & 100.46 & 262.04 & 239.23\\
1.00 & 202.35 & 99.92 & 261.04 & 235.35\\
\midrule
\prefername{} & \textbf{217.49} & \textbf{103.98} & 255.74 & \textbf{292.47}\\
\bottomrule
\end{tabular}
\caption{Score fusion (SumR) on each dataset's evaluation gallery. All results are from our own evaluations. We rank videos by $\alpha S_{\rm MSC}+(1-\alpha)S_{\rm CLIP}$, where $S_{\rm MSC}$ is the native MSC score and $S_{\rm CLIP}$ is the maximum frozen CLIP query--frame cosine similarity over cached frames. Bold marks the highest score in each column.}\label{tab:fusion}
\end{minipage}
\par\medskip
\centering
\small
\setlength{\tabcolsep}{6pt}
\renewcommand{\arraystretch}{1.13}
\begin{tabular}{@{}lcccc@{}}
\toprule
Representation & Spearman & Top-10 overlap & Peak hit & Peak retention\\
\midrule
Frozen CLIP & 1.000 & 100.00 & 56.19 & 100.00\\
MSC at shared positions & 0.459 & 30.70 & 53.06 & 67.29\\
Frame-context branch & 0.657 & 60.63 & 60.64 & 83.08\\
Detail-preserving branch & 0.968 & 83.74 & 60.36 & 84.63\\
\bottomrule
\end{tabular}
\caption{Feature preservation on QVHighlights. Overlap, hit and retention are reported as percentages.}\label{tab:pres}
\end{table*}

\section{Feature Preservation Analysis}\label{sec:supp-preservation}

\paragraph{Evaluation protocol.}
To understand the representations behind the retrieval scores, we examine how adaptation changes visual features on the QVHighlights validation split. To control for sampling in Table~\ref{tab:pres}, we evaluate MSC at the same temporal positions as \prefername{}. For each event, we average the normalized frame features within its trimmed annotation intervals and normalize the resulting vector. This vector lets us rank events from other videos by cosine similarity and compare each ranking with frozen CLIP using Spearman correlation and top-10 neighbor overlap.

To test whether adapted features still match the annotated moments, we also analyze the location of each query's similarity peak. A peak counts as a hit if the center of the highest-scoring sample lies in an original annotated interval. Among queries for which frozen CLIP already hits, peak retention is the fraction whose adapted peak falls within the same annotated interval. In reporting the preservation metrics, we average within each video and then weight videos equally. We estimate confidence intervals from 5,000 paired bootstrap resamples of videos with a fixed candidate pool.

\paragraph{Preservation results.}
The detail-preserving branch most closely preserves frozen CLIP's cross-video event relationships in Table~\ref{tab:pres}. It exceeds the frame-context branch and MSC in both agreement with the overall similarity ranking and top-10 overlap.

The detail-preserving and frame-context branches achieve similar scores on the peak metrics. Both exceed MSC at the same sampling positions, with the detail-preserving branch gaining 7.30 percentage points in peak hit and 17.34 points in peak retention. The corresponding 95\% bootstrap confidence intervals are 3.93 to 10.50 and 13.42 to 21.35 percentage points.

To complement the event-level analysis in Table~\ref{tab:pres}, Fig.~5 in the main paper shows t-SNE plots of the same 78 frames across all representations. We select six reference frames in the frozen CLIP space and retrieve the 12 nearest frames from other videos for each reference. Colors track those frozen CLIP neighborhoods across panels. At the frame level, our detail-preserving branch keeps the original neighborhoods well separated.

\section{Additional Ablation Studies}\label{sec:supp-ablations}

\paragraph{Evaluation protocol.}
To isolate the effect of the temporal encoder, we keep the matching paths, BPC, relation and ranking terms, and dataset-specific checkpoint selection fixed. For the cross-domain ablations, we select checkpoints on each source dataset and evaluate them on the target datasets. We keep source preprocessing and score weights fixed across targets. For the main-paper cross-domain comparison, we take the results for MS-SL, GMMFormer, GMMFormer v2 and MSC from TF-PRVR and reproduce the results for AMDNet, HLFormer and Holmes using checkpoints selected on each of the three source datasets.

\par\smallskip\noindent\begin{minipage}{\linewidth}\centering
\footnotesize
\setlength{\tabcolsep}{2pt}
\renewcommand{\arraystretch}{1.13}
\begin{tabular}{@{}lccc@{}}
\toprule
 & UniLSTM & Transformer & BiLSTM\\
\midrule
\rlap{Params}\hphantom{Params, M} & 10.234M & 9.055M & 9.054M\\
AN & \meanSD{217.607}{0.064} & \meanSD{215.589}{0.713} & \meanSD{217.489}{0.090}\\
QVH & \meanSD{292.753}{0.197} & \meanSD{282.258}{1.056} & \meanSD{292.473}{0.162}\\
TVR & \meanSD{252.002}{0.652} & \meanSD{250.182}{0.529} & \meanSD{255.738}{0.139}\\
Charades & \meanSD{102.410}{0.109} & \meanSD{95.950}{1.128} & \meanSD{103.978}{0.265}\\
\bottomrule
\end{tabular}
\captionof{table}{Temporal encoder replacements within \textcolor{preferPreserve}{Pre}\textcolor{preferFeature}{Fe}\textcolor{preferRefine}{R}.}\label{tab:encoder}
\end{minipage}\par\smallskip

\begin{table*}[!t]
\centering
\fontsize{7.3}{8.6}\selectfont
\setlength{\aboverulesep}{1pt}
\setlength{\belowrulesep}{1.3pt}
\setlength{\tabcolsep}{0pt}
\renewcommand{\arraystretch}{1.04}
\begin{tabular}{@{}>{\centering\arraybackslash}m{14pt}>{\raggedright\arraybackslash}m{96pt}*{6}{>{\centering\arraybackslash}m{\dimexpr(\linewidth-110pt)/12-1pt\relax}>{\centering\arraybackslash}m{\dimexpr(\linewidth-110pt)/12+1pt\relax}}@{}}
\toprule
\multirow{2}{*}{ID} & \multirow{2}{*}{\textbf{Model}} & \multicolumn{2}{c}{\textbf{TVR$\to$Act}} & \multicolumn{2}{c}{\textbf{Cha$\to$Act}} & \multicolumn{2}{c}{\textbf{Act$\to$TVR}} & \multicolumn{2}{c}{\textbf{Cha$\to$TVR}} & \multicolumn{2}{c}{\textbf{Act$\to$Cha}} & \multicolumn{2}{c}{\textbf{TVR$\to$Cha}}\\
\cmidrule(lr){3-4}\cmidrule(lr){5-6}\cmidrule(lr){7-8}\cmidrule(lr){9-10}\cmidrule(lr){11-12}\cmidrule(lr){13-14}
 &  & \textbf{R@1} & \textbf{SumR} & \textbf{R@1} & \textbf{SumR} & \textbf{R@1} & \textbf{SumR} & \textbf{R@1} & \textbf{SumR} & \textbf{R@1} & \textbf{SumR} & \textbf{R@1} & \textbf{SumR}\\
\midrule\midrule
\rowcolor{FullGreen}(0) & \textbf{\prefername{}} & \textbf{14.36} & \textbf{169.55} & \textbf{16.59} & \textbf{181.52} & \textbf{18.03} & \textbf{175.47} & \textbf{16.88} & \textbf{169.39} & \textbf{2.67} & \textbf{77.01} & \textbf{2.68} & \textbf{77.97}\\
\midrule
\rowcolor{GroupGray}\multicolumn{14}{l}{\textit{Efficacy of Matching Paths}}\\
(1) & \textit{w/o} frame-context path & 14.44 & 169.80 & 16.59 & 181.21 & 17.37 & 170.76 & 16.59 & 166.51 & 2.69 & 74.71 & 2.64 & 77.43\\
(2) & \textit{w/o} detail-preserving path & 14.40 & 169.55 & 16.34 & 180.52 & 17.77 & 173.42 & 16.57 & 167.50 & 2.63 & 76.97 & 2.42 & 76.62\\
(3) & \textit{w/o} clip-context path & 14.26 & 170.24 & 15.53 & 176.83 & 17.14 & 171.46 & 15.92 & 164.10 & 2.58 & 76.85 & 2.46 & 78.16\\
\midrule
\rowcolor{GroupGray}\multicolumn{14}{l}{\textit{Efficacy of Residual Adaptation}}\\
(4) & \textit{w/o} frame-context residual & 11.12 & 151.01 & 12.62 & 160.59 & 14.03 & 151.82 & 11.49 & 138.36 & 1.64 & 67.61 & 2.47 & 73.63\\
(5) & \textit{w/o} clip-context residual & 11.46 & 149.68 & 7.64 & 118.06 & 13.43 & 145.14 & 7.81 & 110.47 & 1.91 & 63.90 & 2.04 & 73.60\\
(6) & \textit{w/o} all residuals & 5.62 & 104.32 & 0.49 & 18.45 & 2.33 & 50.15 & 0.23 & 13.67 & 0.78 & 40.27 & 1.16 & 59.57\\
\midrule
\rowcolor{GroupGray}\multicolumn{14}{l}{\textit{Efficacy of BPC}}\\
(7) & \textit{w/o} BPC & 14.60 & 169.74 & 16.61 & 181.47 & 17.98 & 174.90 & 16.61 & 168.54 & 2.31 & 76.24 & 2.37 & 76.24\\
\bottomrule\bottomrule
\end{tabular}
\caption{Cross-domain ablations in six transfer directions.}\label{tab:xfer}
\end{table*}

\paragraph{Temporal encoder replacements.}
In the full model, the frame-context and clip-context branches share a BiLSTM with 384 hidden units per direction. To test alternatives, we replace this encoder with either a unidirectional LSTM with 768 units or a one-layer video Transformer with 768-dimensional outputs. As Table~\ref{tab:encoder} shows, the BiLSTM achieves competitive results across all four datasets with the fewest parameters.

\paragraph{Auxiliary losses.}
We remove each auxiliary loss in turn. On Charades-STA, removing the text-relation loss lowers mean SumR by 0.125 points across three seeds, while removing the hard-ranking loss lowers it by 0.457 points. The results show that both auxiliary losses improve retrieval.

\paragraph{Cross-domain ablations.}
To measure the contribution of each branch to transfer, we disable its score during training and evaluation, then renormalize the two remaining weights. Table~\ref{tab:xfer} averages the matching-path results over three seeds. Across the six transfer directions, removing the frame-context, detail-preserving and clip-context paths reduces mean SumR by 1.75, 1.05 and 2.21 points, respectively.

For the residual ablations, we keep the matching paths and use Xavier initialization for the ablated output heads. All residual ablations lower SumR in every transfer direction. Replacing BPC with cross-entropy lowers mean SumR across transfer directions.

To check whether the matching-path results are consistent across seeds, we report the change in transfer SumR for each run in Table~\ref{tab:paired-transfer}. Removing any path lowers average SumR in all three runs.

\begin{table}[!htb]
\centering\footnotesize
\setlength{\tabcolsep}{0pt}
\renewcommand{\arraystretch}{1.04}
\begin{tabular*}{\linewidth}{@{\extracolsep{\fill}}clrrr@{}}
\toprule
ID & \textbf{Model} & \multicolumn{3}{c}{\textbf{Paired $\Delta$SumR}}\\
\midrule
(1) & \textit{w/o} frame-context path & -1.84 & -1.92 & -1.48\\
(2) & \textit{w/o} detail-preserving path & -1.07 & -0.84 & -1.25\\
(3) & \textit{w/o} clip-context path & -1.54 & -3.50 & -1.59\\
\bottomrule
\end{tabular*}
\caption{Change in transfer SumR for seeds 1--3.}\label{tab:paired-transfer}
\end{table}

\section{Computational Efficiency}\label{sec:supp-efficiency}

\paragraph{Training cost.}
To measure training cost, we time five FP32 epochs after warmup on a single NVIDIA L40, with 128 videos per batch. The timer covers loading, forward and backward passes, and optimizer updates. We also amortize each hard-negative mining refresh over five epochs to account for its cost. Backbone extraction, validation and checkpoint writing are outside the timed training loop. Over the same epochs, we report the largest memory allocation in decimal GB.

\paragraph{Indexing and query latency.}
At inference time, we measure offline indexing and online query latency separately. For indexing, we average the time for preprocessing, gallery encoding and cache construction over five builds, then add one timed cache conversion for \prefername{}. For query latency, we time encoding, scoring and ranking on 32 fixed queries with three warmups and five timed runs per query. We use publicly released code for the baselines. To reduce latency, \prefername{} uses normalized FP16 gallery caches with FP32 accumulation. We then select the top 25\% of videos by the clip-context score $s_C$ and rerank them with all three branches. Including candidate selection, query latency is 0.767\,ms on TVR and 1.348\,ms on ActivityNet. With the same checkpoints, recall differs from native FP32 full-gallery scoring by less than 0.01 percentage points at every reported cutoff.

\paragraph{Full-gallery FP32 retrieval.}
To measure the cost of scoring the entire gallery, we also time \prefername{} with FP32 gallery caches. Using the same checkpoints, GPU and timing protocol, we compute all three matching scores for every video via fused reductions. This full-gallery setting takes 3.024\,ms per query on TVR and 5.962\,ms on ActivityNet, remaining substantially faster than all baselines reported in Table~4 of the main paper on both datasets.

\end{document}